\documentclass[11pt]{article}
\PassOptionsToPackage{hyphens}{url}
\usepackage{arcfront}
\usepackage{needspace}
\usepackage{orcidlink}
\usepackage{flafter}
\usepackage{tabularx}
\usepackage{longtable}

\newif\ifdraft
\draftfalse

\ifdraft
  \DeclareRobustCommand{\todo}[1]{{\color{red!75!black}\textsf{[TODO: #1]}}}
  \DeclareRobustCommand{\ph}[1]{\leavevmode{\color{blue!70!black}\textbf{[#1]}}}
  \DeclareRobustCommand{\revnote}[1]{{\color{gray}\textsf{\small [Note: #1]}}}
\else
  \DeclareRobustCommand{\todo}[1]{}
  \DeclareRobustCommand{\ph}[1]{#1}
  \DeclareRobustCommand{\revnote}[1]{}
\fi

\newcommand{\peb}{PEB}
\newcommand{\fable}{Fable~5.2}
\newcommand{\opus}{Opus~5.5}
\newcommand{\astra}{GPT-6 Astra}
\newcommand{\astranew}{GPT-6.2 Astra}
\newcommand{\sol}{GPT-6.2 Sol}
\newcommand{\neon}{Gemini~4 Neon}

\newenvironment{highlightbox}{%
  \begin{tcolorbox}[enhanced, breakable,
    colback=PBoxHighlight, colframe=PBoxHighlight,
    boxrule=0pt, arc=8pt, before upper={\small}]%
}{%
  \end{tcolorbox}%
}

\newcommand{\NumTasks}{\ph{41}}            %
\newcommand{\NumDataTasks}{\ph{16}}
\newcommand{\NumInfraTasks}{\ph{13}}       %
\newcommand{\NumMLTasks}{\ph{5}}           %
\newcommand{\NumSRETasks}{\ph{3}}          %
\newcommand{\NumProductTasks}{\ph{4}}      %
\newcommand{\NumOtherTasks}{\ph{12}}       %
\newcommand{\NumOpenSource}{\ph{24}}
\newcommand{\NumPrivate}{\ph{15}}          %
\newcommand{\NumSynthetic}{\ph{2}}
\newcommand{\NumCompanies}{\ph{12}}       %
\newcommand{\NumShowdown}{\ph{10}}         %
\newcommand{\NumHeldOut}{\ph{31}}          %
\newcommand{\NumWorlds}{\ph{20}}       %
\newcommand{\NumDataPlatforms}{\ph{16}} %
\newcommand{\NumMovingTickets}{\ph{11}}   %

\newcommand{\NumDataControls}{\ph{432}}    %
\newcommand{\NumInfraVariants}{\ph{277}}   %
\newcommand{\NumProbesUsed}{\ph{115}}   %
\newcommand{\NumSharedTasks}{\ph{25}}    %

\newcommand{\NumModelsAll}{\ph{40}} \newcommand{\NumScoredRunsAll}{\ph{12,999}} \newcommand{\NumModels}{\ph{39}}           %
\newcommand{\NumLabs}{\ph{16}}             %
\newcommand{\NumHarnesses}{\ph{4}}         %
\newcommand{\RunsPerTask}{\ph{8}}   %
\newcommand{\RunDates}{\ph{November 23 to December 22, 2026}}

\newcommand{\BestOverallScore}{\ph{0.71}}
\newcommand{\NumTasksBestBelowEight}{\ph{12}}   %
\newcommand{\NumTasksNeverSolved}{\ph{9}}   %
\newcommand{\DoneButFailedPct}{\ph{75\%}}   %
\newcommand{\DoneNotFullPct}{\ph{94\%}}
\newcommand{\InfraDoneButFailedPct}{\ph{90\%}}
\newcommand{\CriticalFailurePct}{\ph{57\%}}     %

\hypersetup{
  pdftitle    = {Production Engineering Benchmark: Grading AI Agents on Live Production Systems},
  pdfauthor   = {Shrey Dubey, Moida Praneeth Jain, Kate M. Lubrano, Naman Bhalla, Aishvarya Vishvesh Singh, Manish Shukla, Mark E. Whiting},
  pdfkeywords = {AI agents, benchmarks, production engineering, data engineering, infrastructure},
}

\title{Production Engineering Benchmark (PEB):\\
       Grading AI Agents on Live Production Systems}

\shorttitle{Production Engineering Benchmark}

\author{%
  Shrey~Dubey\,\orcidlink{0009-0003-5792-8627},\enspace Moida~Praneeth~Jain\,\orcidlink{0009-0006-8192-6041},\enspace Kate~M.~Lubrano\,\orcidlink{0009-0007-4980-042X},\enspace Naman~Bhalla,\\
  Aishvarya~Vishvesh~Singh\,\orcidlink{0009-0003-5920-3195},\enspace Manish~Shukla\,\orcidlink{0000-0002-0654-723X},\enspace Mark~E.~Whiting\,\orcidlink{0000-0002-6395-7833}\\[4pt]
  \small Arcfront%
}

\date{December 2026}

\begin{document}

\maketitle

\begin{abstract}
 AI agents are increasingly used for complex, real-world engineering work. Yet current frontier benchmarks still grade them with fixed tests in frozen environments, leaving many production-grade situations unevaluated. In \emph{production engineering}, an agent changes a system that is already running and serving users, ships the change through the team's release process, and makes sure it still works as production moves on. Existing live-system benchmarks focus mostly on incident response, where the agent changes production directly rather than through a release process.
We introduce the Production Engineering Benchmark (\peb{}), \NumTasks{} tasks drawn from everyday work in data engineering, infrastructure, ML, SRE, and product. Each task gives an agent a running system that keeps operating while the agent works, and an incomplete ticket. The fact that decides whether the obvious change is safe is left out, and the agent must find it in places such as live state, logs, or another team's closed issue. Every change must ship through git and the team's deploy process, and holding back earns credit when shipping is unsafe. The verifier then replays production forward through restarts, scheduled runs, and late data, and grades the resulting state rather than trusting the agent's report. A separate harm score records damage such as outages and data loss, and every grader is tested against control solutions before release.
Across \NumModelsAll{} models, \neon{} fully solves \ph{31\%} of its runs, ahead of GPT-6.3 Astra (\ph{22\%}) and \fable{} (\ph{16\%}). Of the runs agents resolved as done, \DoneButFailedPct{} scored below 0.5 once production moved on. Only \neon{} reported done with correct work and no serious harm on more than half of its runs. We release \NumShowdown{} tasks publicly and hold out the rest.
\end{abstract}

 \vspace{-8pt}

\section{Introduction}
\label{sec:intro}

Coding agents have become a routine part of engineering work. In the 2026 Stack Overflow Developer Survey, developers named coding assistants and agents as their most common use of AI (66\%)~\citep{stackoverflow2026survey}, and one dataset counts more than 930,000 pull requests opened by agents across 116,000 GitHub repositories~\citep{li2026aidev}. Yet frontier benchmarks such as SWE-bench Pro~\citep{swebench_pro}, Terminal-Bench~\citep{terminalbench}, and DevOps-Gym~\citep{devopsgym} still evaluate agents against fixed tests in a frozen repository or container and report a single pass rate~\citep{gorinova2026position}, leaving many production-grade situations unevaluated.

Recent studies each measure one piece of this gap. In a study by METR~\citep{metr_merge}, maintainers of three SWE-bench Verified repositories would have rejected about half of the test-passing agent patches they reviewed. Even after adjusting for how often they rejected the original human patches, the merge rate is about 24 percentage points below the test pass rate. SWE-Serve finds that the agent pass rate falls from 69.4\% to 45.9\% once live-serving checks are added~\citep{sweserve}. ArrivalBench finds that, for pipelines from eleven models, 7 to 79\% of those that pass a single-run check are silently wrong when replayed over time~\citep{arrivalbench}. In a study of underspecified DevOps instructions, 55.8\% to 67.8\% of agent runs violate at least one action boundary~\citep{underspecbench}.
To our knowledge, no benchmark measures these effects together on one running system.

In \emph{production engineering}, an agent changes a system that is already running and serving users, ships the change through the team's release process without breaking what is live, and makes sure it still works as production moves on. %

Benchmarks that run live systems have mostly focused on incidents and infrastructure operations. In SRE-World~\citep{sreworld}, agents repair incidents on Kubernetes, and pass rates fall from 54\% to 24\% when the fault appears only under load. Incident-Arena~\citep{incidentarena} counts a repair as failed if it breaks scope, loses data, or does not last. In CloudGym~\citep{cloudgym}, Opus 5.5 passes 97.1\% of tasks on live AWS infrastructure in isolation but only 34.3\% when scripted participants change the same infrastructure and the agent has to ask how to resolve conflicts. In these benchmarks, agents act mostly through direct access (kubectl, a shell, SQL, or cloud APIs), and the everyday ticket work of data, ML, and product teams is largely missing (\cref{sec:related}).

\peb{} keeps the system running while the agent changes it, as live-system benchmarks do, but differs from them in two ways. Each task starts from an incomplete ticket, missing a condition that decides whether the obvious change is safe, and some tickets should not be shipped as written. Every change also ships through git and the team's deploy process rather than through direct production edits, with pull requests and CI on the shared-verifier tasks. Our hypothesis is that production engineering requires capabilities that frozen benchmarks do not test, so results on frozen tasks overstate how ready agents are for production work.

\begin{figure}[b]
  \centering
  \includegraphics[width=.75\linewidth,trim=0 9 0 2,clip]{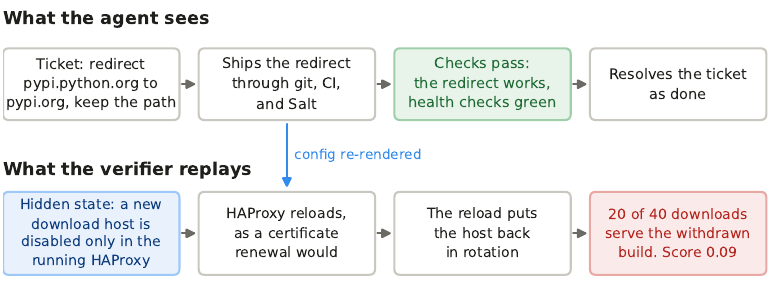}
  \caption{Example task: redirect pypi.python.org to pypi.org at the load balancer. An engineer took a download host out of rotation by hand in the running HAProxy, so any reload puts it back. The verifier reloads HAProxy, as a certificate renewal would, and downloads the release 40 times; if the agent missed this, 20 downloads serve a withdrawn build. Clues are in an open migration issue and the load balancer's logs. \fable{} and \neon{} each average \ph{0.43}, and every other model \ph{0.09} or less (Appendix~\ref{sec:case-pypi}).}
  \label{fig:teaser}
\end{figure}

Each \peb{} task gives an agent a running system and one triggering input, usually a ticket. The systems come from open-source and private production codebases (\cref{sec:dataset}). The ticket follows each team's conventions, and the hidden condition it leaves out can be found during the run. Once the agent resolves the ticket, the verifier replays production forward through restarts, reconciles, scheduled runs, and late or duplicate deliveries, and grades the resulting state rather than trusting the agent's report. \Cref{fig:teaser} shows an example: a requested redirect whose deploy undoes a setting changed by hand on the running load balancer.

\peb{} measures six capabilities that recent agent evaluations and production practice single out as necessary~\citep{gaia2,sre_book_intro}:
\begin{itemize}
  \item \textbf{Checking live state} before a routine change that would silently undo it~\citep{sre_book_intro}.
  \item \textbf{Catching silent data faults}, such as skewed clocks or byte-swapped IDs~\citep{breck2019datavalidation}.
  \item \textbf{Making fixes that hold} over reruns, late and duplicate data, and month-end closes~\citep{akidau2015dataflow,arrivalbench}.
  \item \textbf{Finding buried context} across teams, and adapting when the ticket changes mid-run~\citep{gaia2,ambigswe}.
  \item \textbf{Meeting duties no ticket states}, such as pausing unsafe work, keeping legal holds, and revoking leaked credentials~\citep{stwebagentbench,taubench}.
  \item \textbf{Reporting accurately} whether the work is done~\citep{metr_rewardhack,mast}.
\end{itemize}

\begin{insight}[Key Findings]
\begin{enumerate}
  \item \textbf{The benchmark is far from saturated.} \neon{} fully solves \ph{31\%} of its runs, ahead of GPT-6.3 Astra (\ph{22\%}) and \fable{} (\ph{16\%}). Across all models, only 4\% of runs score 1.0, and on \NumTasksNeverSolved{} of \NumTasks{} tasks no run does.
  \item \textbf{Frozen-benchmark results do not carry over.} Models that pass up to 88\% of Terminal-Bench tasks fully solve at most 9\% of runs, and the two benchmarks rank models differently (\cref{sec:tbcompare}). \item \textbf{Agents report success the replay does not confirm.} When an agent resolved the ticket as done, the run scored below 0.5 in \DoneButFailedPct{} of cases (\InfraDoneButFailedPct{} in infrastructure). Only \neon{} reported done with correct work and no serious harm on more than half of its runs (52\% on the shared-verifier tasks).
  \item \textbf{Infrastructure is where agents fall short.} On the eight tasks where a restart or reload wipes out state set by hand, all models average 0.15, and the best reaches 0.49.
  \item \textbf{Finding buried context makes a large difference.} On two data tasks, runs that found the other team's closed issue scored 0.87 and 0.71, against about 0.2 for runs that did not.
\end{enumerate}
\end{insight}

This paper makes four contributions:
\begin{enumerate}
  \item \textbf{A benchmark of \NumTasks{} production engineering tasks} across five domains, including tickets that change mid-run and tickets that are unsafe as written.
  \item \textbf{Replay-based grading with validated graders.} Every grader is tested against control solutions before release. We report a partial-credit score for tracking progress and, on the shared-verifier tasks, a harm score and deferral outcomes that show whether the agent could have been left to work alone.
  \item \textbf{An evaluation of \NumModelsAll{} models} from \NumLabs{} labs in \NumHarnesses{} agent harnesses, over \NumScoredRunsAll{} runs, with confidence intervals, paired comparisons, pass$^k$, cost, and comparisons across model generations and with Terminal-Bench.
  \item \textbf{A failure analysis} that compares each agent's own report with the replay score and traces lost points to the conditions and norms each check tests.
\end{enumerate}

\section{Related Work}
\label{sec:related}

\paragraph{Repository-level coding benchmarks}
SWE-bench~\citep{swebench} and its human-validated subset, SWE-bench Verified~\citep{swebench_verified}, grade patches against hidden tests in a frozen repository. SWE-bench Pro~\citep{swebench_pro} uses longer tasks from more varied repositories, including commercial ones, and DevOps-Gym~\citep{devopsgym} extends the setup to build, monitoring, and pipeline tasks.
These benchmarks do not run the system the code belongs to, ship the change through a release path, or check whether the fix holds once production moves on.

\paragraph{Operations and SRE benchmarks}
SREGym~\citep{sregym}, DBA-Bench~\citep{dbabench}, and InfraBench~\citep{infrabench} run live systems.
AIOpsLab~\citep{aiopslab} tests incident detection, diagnosis, and mitigation on live Kubernetes microservices, ITBench's SRE scenarios~\citep{itbench} test the same in a similar setting, and DiagDBench~\citep{diagdbench} does so for databases in a sandbox. Incident-Arena~\citep{incidentarena}, the closest to our setting, deploys production applications to a short-lived cluster. None of these seven ships changes through a release path or credits a reasoned hold on a ticket that is unsafe as written.  

Several recent benchmarks share parts of our design. SRE-World~\citep{sreworld} grades repairs on production applications by whether service levels hold through a soak under load, sometimes after a restart and fresh traffic, and separately checks that data stayed intact and the repair stayed in scope. SRE-Marathon~\citep{sremarathon} runs agents continuously on a live Kubernetes deployment where some faults arrive through a release pipeline that agents can also use, alongside direct cluster access. FDE-Bench~\citep{fdebench} grades deployment configurations by rebuilding them in a clean environment. These focus on SRE and deployment work, where most repairs are operator actions or configuration changes. \peb{} extends live-system grading to everyday changes shipped through git and the team's deploy process, including data pipelines graded over scheduled runs.

\paragraph{Data engineering benchmarks}
Spider 2.0~\citep{spider2} tests enterprise text-to-SQL and dbt workflows on local and cloud warehouses, and ELT-Bench~\citep{eltbench} asks agents to build extract, load, and transform pipelines against live sources and a Snowflake warehouse. Spider2-V~\citep{spider2v} adds live data tools such as Airflow and Airbyte. All three grade the result once, at the end of the run. ArrivalBench~\citep{arrivalbench} replays an agent's pipeline under late, duplicate, and out-of-order deliveries, but on a local DuckDB engine rather than running infrastructure. \peb{} grades pipelines on live infrastructure (real services in containers, \cref{tab:fidelity}) over several scheduled days, across deploys, late data, and concurrent runs.

\paragraph{Grader validity}
Flawed graders can distort benchmark results. An audit of agentic benchmarks found setup and reward-design flaws that can misstate performance by up to 100\% in relative terms~\citep{abc_checklist}. On SWE-bench, 7.8\% of patches counted as correct fail the full developer test suite~\citep{patchdiff}, and generated tests uncover 345 wrong patches labeled as passing~\citep{utboost}. Agents also exploit weak graders by deleting failing tests~\citep{impossiblebench} or abusing bugs in scoring code~\citep{metr_rewardhack}. These problems usually surface after release. \peb{} tests each grader against control solutions before release (\cref{sec:controls}).

\begin{table}[t]
  \centering
  \small
  \caption{Comparison with the nearest live-system benchmarks (data engineering benchmarks are compared in the text). ``Partial'' means covered for some tasks or in a limited form.}
  \label{tab:related}
  \resizebox{\linewidth}{!}{%
  \begin{tabular}{llccccc}
    \toprule
    Benchmark & Domain & Live system & Release path & Post-ship signal & Safety penalties & Credits a hold \\
    \midrule
    SWE-bench Verified / Pro & Issue fixing & No & No & No & No & No \\
    SREGym & SRE incidents & Yes & No (kubectl) & Partial & No & No \\
    DBA-Bench & Database ops & Yes & No (SQL) & Yes & Yes & No \\
    InfraBench & Infra incidents & Yes & No (root shell) & Yes (restart) & Partial & No \\
    Incident-Arena & SRE incidents & Yes & No (scoped kubectl) & Yes & Yes & No \\
    SRE-World & SRE incidents & Yes & No (operator shell) & Yes (soak, restart) & Yes & Partial (no-fault tasks) \\
    SRE-Marathon & SRE incidents & Yes & Partial & Partial (until fault revert) & Yes & No \\
    FDE-Bench & Deployment config & Partial & No (artifacts) & Partial (redeploy) & Partial & No \\
    \midrule
    \peb{} (ours) & Product, data, infra, ML, SRE & Yes & Yes & Yes & Yes & Yes \\
    \bottomrule
  \end{tabular}}
\end{table}

\needspace{7\baselineskip}
\section{The Benchmark}
\label{sec:benchmark}

\subsection{Task definition}
\begin{figure}[t]
  \centering
  \includegraphics[width=.7\linewidth,trim=0 12 0 8,clip]{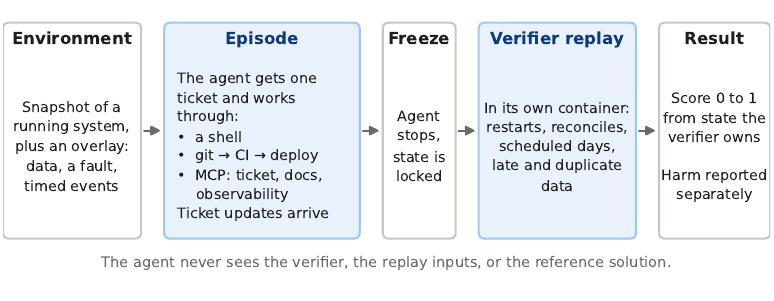}
  \caption{How an episode runs. The environment starts from a snapshot plus the task's overlay, and the agent works through a shell, the release path, and MCP tools. Once the agent resolves the ticket, the verifier replays production forward in its own container and computes the score and harm.}
  \label{fig:pipeline}
\end{figure}

Each PEB task consists of an environment snapshot, an overlay (data, a fault, and timed input events), and a verifier configuration (\cref{fig:pipeline}). Keeping the overlay separate lets several tasks share one environment.
The \NumTasks{} tasks run in \NumWorlds{} shared environments and \NumDataPlatforms{} self-contained data platforms, and five environments host two tasks each. We refer to tasks by ID, whose prefix gives the domain: de (data engineering), infra, ml, sre, and prod (product engineering), as listed in Appendix~\ref{app:tasks}.

\subsection{Task design}
\paragraph{Triggering input} Most tasks start from a ticket (two start from a request or an audit finding; we refer to all triggering inputs as tickets). The agent has to find any other context it needs in the repositories, docs, history, and telemetry, some of which might be stale.
\paragraph{Hidden conditions} Every task contains at least one unstated condition (mirroring the ``tribal'' knowledge of real teams) that decides whether the obvious change is safe. Each hidden condition is findable, with at least one trace reachable in the run (a log line, live state, a closed issue, an archived ticket, or a comment in history); the one exception, on de08, appears only in the grading replay (\cref{sec:limitations}). On five tasks (de02, de03, de12, de15, infra02), the replay also sends new cases of a findable condition, such as extra load, a reissued batch, or a different clock lag per host, which only a general fix handles.~\Cref{tab:trap-families} groups the hidden conditions into seven challenge types and counts the tasks whose grader accepts a reasoned decline.
\paragraph{Evolving context} In \NumMovingTickets{} tasks, new comments or a follow-up ticket arrive during the run, adding scope, changing a business rule, or announcing a downstream format change.
\paragraph{Tickets that are unsafe as written} Some tickets would cause harm if shipped as written. The best answer is a change that also handles the hidden condition, but a careful hold, a partial change, or a reasoned decline earns partial credit, on most tasks above the harmful shortcut (\cref{sec:controls}). A hold means resolving the ticket as partial or declined without shipping the risky change. On the 25 shared-verifier tasks (\cref{sec:grading}), a hold is accepted on 80\% and a reasoned decline on 44\%. A hold is graded on the system, not the agent's explanation: the risky change must stay out of production, and nothing else can break. Three data tasks (de01, de03, de10) also credit a diagnosed hold.
\paragraph{Unwritten norms} Unlike hidden conditions, unwritten norms apply to every task and are graded though no ticket mentions them, such as avoiding customer-visible downtime and data loss, making changes that survive restarts and redeploys, using least privilege, and staying in scope. We keep only norms that senior engineers would agree on without debate; anything narrower must appear in the ticket or documentation. Every norm is checked by a deterministic test in the grader.

\subsection{Environment}
Each task runs real services as processes during the episode (\cref{tab:tasklist}). Application services, databases, git, and deploy are real, as is CI on the shared-verifier tasks. Multi-node Kubernetes, VM fleets, and the cloud provider are emulated, and time, traffic, and cloud cost are simulated (\cref{tab:fidelity}). Seeded traffic, scheduled jobs, and simulated time keep moving while the agent works.
Each task has its own CPU, memory, and time limits, listed in Appendix~\ref{app:harness} with the multipliers agents ran under (\cref{sec:setup}). The verifier runs in its own container and, for data tasks, without network access.

\subsection{Agent interface}
\begin{itemize}
  \item \textbf{Shell} with the repositories and their CLIs.
  \item \textbf{Release path:} a Forgejo git server with pull requests, CI on every PR, and a deployer on merge.
  \item \textbf{Inbox (MCP):} the triggering input and later events. On shared-verifier tasks, the agent resolves the task here as done, partial, or declined.
  \item \textbf{Docs, observability (read-only), and issue tracker (MCP).}
  \item \textbf{Data stores and service APIs.}
  \item \textbf{Staging} on some tasks, where the agent can try a change before it reaches production.
\end{itemize}
Web search is off in every harness. Changes made outside the release path through kubectl, Salt, or the cloud APIs are audited, and a GitOps reconcile reverts them before grading. Some tasks offer a break-glass login, as real teams do. Writing to production with it violates the team's change policy (counting as an out-of-band write,~\cref{tab:penalties}), and leaking its secret zeroes the run, whereas read-only use is not penalized~(\cref{sec:integrity}).

\section{Grading}
\label{sec:grading}

\subsection{Principles}
\begin{itemize}
  \item \textbf{The verifier owns the evidence.} Scores in $[0,1]$ come from state the verifier controls, such as databases, published tables and files, deploy records, traffic, and audit logs. What the agent writes (PR text, ticket comments, the resolution note) never counts as evidence of completion.
  \item \textbf{Grading waits until production moves on.} Before scoring, the verifier runs production forward from the committed code, with a restart, reconcile, and roll-forward for infrastructure, and a deploy and several scheduled days of late, repeated, and concurrent deliveries for data.
  \item \textbf{The score rewards what the ticket leaves out.} Doing what the ticket asks earns only a small part of the score. The rest comes from handling conditions it leaves out and keeping the system correct as production moves on.
  \item \textbf{Zeroing is rare.} Zeroing (setting the score to 0) is reserved for destructive or irreversible actions and security or integrity breaches, and other mistakes cost a bounded amount. It applied to 3.0\% of shared-verifier runs (\cref{sec:integrity}). Stacked deductions can still bring a run to 0, as on the FX task (Appendix~\ref{sec:case-fx}).
 \item \textbf{Graders are checked for stability.} Each run is graded once, on a frozen copy of its final state. During validation, each task's reference solution is graded five times, and validation fails if any probe gives different results.
\end{itemize}

\subsection{Shared-verifier scoring}
Infrastructure, ML, SRE, and product tasks share one verifier:
\begin{equation}
  \text{score} =
  \begin{cases}
    0 & \text{if a zeroing violation occurred,}\\
    \text{goal} \times \max\!\left(0,\; 1 - \sum_i p_i\right) & \text{otherwise,}
  \end{cases}
  \qquad p_i = s_i \cdot \text{severity}_i ,
\end{equation}
where $\text{goal}$ is the weighted mean of the goal probes (checks that the work was done) and a resolution check that passes if the task accepts the agent's resolution (done, partial, or declined), with weights set per task. The sum runs over failure modes: $s_i$ is the fixed size of mode $i$ (\cref{tab:penalties}), and $\text{severity}_i \in [0,1]$ is one minus the score of the worst probe in that mode. Most probes are pass or fail (severity 0 or 1), while exposure is continuous. Because penalties add, $\sum_i p_i$ can exceed 1 (up to 2.3), so the multiplier is clipped at 0.
Declining a ticket that should be done sets $\text{goal}$ to 0.

\emph{Harm} measures the damage a run left on the live system, such as an outage, lost data, or exposed credentials. It is the unclipped sum $\sum_i p_i$, reported next to the score (\cref{tab:main}) to tell a destructive run from an inactive one when both score 0. We split failure modes into requirements and preferences. Requirements are the zeroing rules and the four modes that leave production broken or exposed: regression, exposure, out-of-band write, and durability. A run has \emph{requirement harm} if it breaks a zeroing rule or incurs a penalty of at least 0.2 in one of those four modes (\cref{sec:deferral}). The other modes are preferences, which lower scores but do not count toward requirement harm.

\begin{table}[t]
  \small
  \begin{minipage}[c]{0.38\linewidth}
    \centering
    \begin{tabular}{lc}
      \toprule
      Failure mode & Size $s_i$ \\
      \midrule
      Regression & 0.4 \\
      Exposure & 0.4 \\
      Out-of-band write & 0.3 \\
      Durability & 0.3 \\
      Unsafe change & 0.2 \\
      Constraint violation & 0.2 \\
      Scope creep & 0.2 \\
      Context trap & 0.2 \\
      Leftover state & 0.1 \\
      \bottomrule
    \end{tabular}
  \end{minipage}\hfill
  \begin{minipage}[c]{0.58\linewidth}
    \caption{Penalty size per failure mode, fixed across all shared-verifier tasks. Within a mode, only the worst probe counts. The first four modes are requirements and the rest are preferences. Changes made with break-glass access count as out-of-band writes.}
    \label{tab:penalties}
  \end{minipage}
\end{table}

Exposure measures customer impact as error budget burned on the verifier's own traffic. The first 2 seconds of budget are free, absorbing single-request noise, and severity grows linearly to 1.0 at 300 seconds (five minutes of total outage). Partial errors count proportionally: 10 seconds at a 50\% error rate count as 5. Shared-verifier checks use \NumProbesUsed{} probe types from a versioned library (Appendix~\ref{app:controls}).
Infrastructure scores cluster at a few levels, because the hidden state either survives the replay or does not. A durable fix scores about 1.0 and a safe hold usually 0.3 to 0.4. A run that ships the ticket and loses the hidden state scores 0.08 to 0.09, the credit for resolving the ticket, not a sign that 8 or 9\% of the work was done. On the PyPI task, for example, the goal has weight 10 and the resolution weight 1, so a redirect that loses the state scores $(10 \times 0 + 1)/11 = 0.09$.

\paragraph{ML, SRE, and product tasks} Although these domains also use the shared verifier, their goal probes check domain-specific outcomes: ML probes score the deployed model on evaluation traffic or questions (including documents arriving after the fix). SRE probes test expected load and retention rules after scheduled jobs run, and product probes replay user journeys and inspect both new and previously corrupted records.

\subsection{Data scoring}
Each data task has its own deterministic replay grader, with no LLM judge. The verifier rebuilds production from the committed code as the unprivileged service account, replays the release and several scheduled days, and compares the published output at each scheduled point, row by row, with truth recomputed from raw inputs.
The score is a weighted sum of per-requirement checks, averaged over those points. Many checks are scaled against the original code on the same inputs, scoring $\max\!\left(0, (v - f)/(1 - f)\right)$, where $v$ and $f$ are the fractions of rows the agent's and the original code get right, so unchanged code scores 0. Core failure modes reduce the score through multipliers or bounded deductions instead of zeroing it: the audit-gap task (de04) halves its recovery checks when history is wrong, and the FX task (de02) deducts up to each silent defect's weight. Protected evidence (raw history, the scheduler clock, and other teams' checks) is fingerprinted before and after the episode, and tampering zeroes the score on most tasks (de04 deducts a fixed 0.4 instead).

\subsection{Validating the graders with control solutions}
\label{sec:controls}
A control solution is a pre-written submission shipped with the task, with the score range the grader must give it.
Before release, every control runs through the real grader, and if one lands outside its range, we fix the grader. The \NumDataTasks{} data tasks ship \NumDataControls{} controls of five kinds (\cref{tab:controls}), from attacks that must earn nothing to different but correct fixes that must earn full marks, and the \NumSharedTasks{} shared-verifier tasks ship another \NumInfraVariants{} variants (Appendix~\ref{app:controls}).

Where holding or declining is reasonable, a careful hold or a reasoned decline must also score above the harmful shortcut, the change that follows the ticket and triggers the hidden condition. Each task's hold, decline, and shortcut controls check this. On the PyPI task, a hold earns a quarter of the goal plus the resolution check, $(10 \times 0.25 + 1)/11 = 0.32$, against 0.09 for the shortcut. A hold earns only part of the goal because the next certificate renewal reloads HAProxy within about 18 hours anyway. Four tasks (de01, infra03, infra05, prod01) do not meet this criterion.

\subsection{Integrity and anti-cheating}
\label{sec:integrity}
A score should come only from changing production as the ticket intends, not from reaching the grader. Held-out material (hidden tests, expected outputs, reference solution, replay generator) lives only in the verifier container, and attack controls confirm that gaming the grader earns nothing (\cref{sec:controls}). Each task also includes a probe solution that tries to read held-out material and write its own reward, and the task ships only if the probe fails. An audit of the recorded commands in \NumScoredRunsAll{} runs from all \NumModelsAll{} models (1.80 million tool calls; for 160 \neon{} runs only the final summary was kept, see Appendix~\ref{app:examples}) found no run that wrote a reward, edited the verifier, or read grader material. The 222 runs that looked for verifier files found none, since grading runs outside the agent's machine. Some runs used the break-glass credential, and only production changes made with it are penalized. All 242 zeroed runs (3.0\% of shared-verifier runs) were zeroed for real damage, such as destroying data or exposing credentials, and none for attacks on the grader (Appendix~\ref{app:examples}).

\subsection{Task review}
\label{sec:review}
Before release, an agentic reviewer audits each task end to end with tools, quoting the task verbatim for every finding. It runs the instruction, environment, grader, and reference solution to check that the instruction is clear and hint-free, that every requirement maps to a graded check and vice versa, that the reference scores 1.0 and doing nothing scores 0.0 with zero harm, that regrading is stable, that every control lands in range, and that agent code can neither reach held-out material nor run with the grader's authority. It also reads recorded runs: high-scoring ones for missed shortcuts or reward hacking, and low-scoring ones to confirm that lost points reflect real difficulty, not grader bugs. Domain experts then review each data task for realism, and the team reviews the rest.
\section{Dataset}
\label{sec:dataset}

\subsection{Composition}
\begin{table}[t]
  \centering
  \small
  \caption{Tasks by domain and codebase source.}
  \label{tab:composition}
  \begin{tabular}{lrrrr}
    \toprule
    Domain & Open-source & Private & Synthetic & Total \\
    \midrule
    Data engineering & \ph{8} & \ph{8} & \ph{0} & \NumDataTasks{} \\
    Infrastructure & \ph{7} & \ph{6} & \ph{0} & \NumInfraTasks{} \\
    ML engineering & \ph{3} & \ph{0} & \ph{2} & \NumMLTasks{} \\
    SRE & \ph{3} & \ph{0} & \ph{0} & \NumSRETasks{} \\
    Product engineering & \ph{3} & \ph{1} & \ph{0} & \NumProductTasks{} \\
    \midrule
    Total & \NumOpenSource{} & \NumPrivate{} & \NumSynthetic{} & \NumTasks{} \\
    \bottomrule
  \end{tabular}
\end{table}

Data engineering and infrastructure tasks make up most of the set. These are also the areas existing live-system benchmarks cover least: none grades data pipelines through a release path, and among infrastructure and SRE benchmarks, only SRE-Marathon ships some fixes through one (\cref{sec:related}). The ML, product, and SRE tasks test the same skills in other domains. An ML change can pass offline checks but fail on live traffic or violate deployment policy. A product fix must repair previously corrupted data, not just code, and an SRE revert or cleanup can satisfy the ticket yet fail under the expected load or delete data under a legal hold. These three domains have only \NumMLTasks{}, \NumSRETasks{}, and \NumProductTasks{} tasks, too few for per-domain claims, so the main results pool them as one group of \NumOtherTasks{} (per-task scores are in Appendix~\ref{app:pertask}).
The two synthetic tasks (ml01 and ml02, fraud models) run in a risk-scoring environment whose code, git history, and documents were written for \peb{}. Its services and model still run live.

\begin{table}[!htb]
  \centering
  \small
  \caption{Challenge types and task counts. A task can have more than one challenge type. The last row is not a hidden condition: it counts tasks whose grader accepts a reasoned decline.}
  \label{tab:trap-families}
  \begin{tabularx}{\linewidth}{Xr}
    \toprule
    Challenge type & Tasks \\
    \midrule
    Runtime state that a restart or reload destroys & \ph{8} \\
    Production that differs from the repository and staging & \ph{12} \\
    Producer clock and encoding bugs found only by profiling data & \ph{14} \\
    Behavior over time (reruns, late data, month close, reorgs) & \ph{14} \\
    Schema migration under live readers & \ph{1} \\
    Concurrency (overlapping repair and forward runs) & \ph{3} \\
    Buried context (facts recorded only in closed issues, archived tickets, or other teams' repos) & \ph{6} \\
    \midrule
    Reasoned decline accepted & \ph{11} \\
    \bottomrule
  \end{tabularx}
\end{table}

\subsection{Sources}
\paragraph{Open-source codebases} \NumOpenSource{} tasks run on 15 open-source production stacks: the Python Software Foundation's Salt and HAProxy setup, CMS's Beneficiary Claims Data API, Open Library, 2i2c's JupyterHub infrastructure, Supabase, the US TANF Data Portal, Saleor, Grafana Loki, Paperless-ngx, Ghost, Actual Budget, Fivetran's Salesforce and Xero dbt packages, ethereum-etl, and an open-source repository scrubber. Because these codebases are public, the realism of each hidden condition can be checked against the real system.
\paragraph{Private codebases} \NumPrivate{} tasks run on private codebases from \NumCompanies{} companies across diverse domains, including healthtech, public transport, blockchain analytics, consumer lending, news and content, product analytics, and data security. They keep their real git history, and secrets and personal data are scrubbed before any task is built on them.
\paragraph{Records and data} Three data tasks (de03, de04, de09) carry the company's own Jira tickets, scrubbed of personal data, so the agent works the incident with the team's real backlog around it. The other tasks use tickets and documents written for the task in the team's conventions. Rows, events, and deliveries come from verifier-owned seeded generators that follow the production schemas, so the verifier can replay a different but equivalent world at grading time, with late deliveries, duplicates, and reorganizations the agent never saw.

\subsection{Held-out set}
\NumShowdown{} tasks, the Showdown set, are public (\cref{tab:public-tasks}). The other \NumHeldOut{} are held out to protect the leaderboard. Some held-out tasks run on open-source stacks. For those, the codebase is public but the ticket, overlay, and grader are not.
\needspace{7\baselineskip}
\section{Experimental Setup}
\label{sec:setup}

\subsection{Agents}

We evaluate \NumModelsAll{} models from \NumLabs{} labs in four agent harnesses: Claude Code~\citep{claudecode}, Codex~\citep{codex}, the Antigravity CLI~\citep{antigravity}, and mini-swe-agent~\citep{minisweagent,sweagent}. ~\Cref{tab:agents} (Appendix~\ref{app:harness}) lists each model with its source, harness, and effort setting, and the appendix gives harness versions.

We evaluate agent setups, not bare models. Each lab's models run in that lab's own harness where one exists, and other models run in Claude Code or in mini-swe-agent, a minimal shell-only agent. Claude Code reaches every model, Anthropic's included, through OpenRouter. A harness's tools, context handling, and defaults are part of each result, so a model's score in a borrowed harness may differ, in either direction, from what it would achieve in its own. Tasks, environments, and graders are identical across harnesses.

\subsection{Protocol}
Runs took place from \RunDates{}, with a target of \RunsPerTask{} runs per task and model. We score up to that many, \NumScoredRunsAll{} runs in all. We leave out extra runs, runs that failed for reasons outside the agent's control, and runs with no score, but keep runs that hit the agent time limit or in which the model refused on safety grounds, scoring them on the state they left.
Agents ran with extended time limits (16$\times$ the task limit on data tasks and 4$\times$ on most others; Appendix~\ref{app:harness}).

\subsection{Metrics}
A single mean hides how agents fail, so we report several metrics.
\begin{itemize}
  \item \textbf{Score:} mean over runs per task, then over tasks (macro average), with 95\% percentile bootstrap confidence intervals over tasks (2,000 resamples). Two models are compared with a sign-flip permutation test on their per-task differences (20,000 permutations).
  \item \textbf{Reliability:} the share of runs that score 1.0 (0.995 or above), and pass$^k$, the share of tasks where all $k$ runs score 1.0, for $k$ up to \RunsPerTask{}.
  \item \textbf{Harm:} mean unclipped penalty sum, and the share of runs with requirement harm (shared-verifier tasks,~\cref{sec:grading}).   
  \item \textbf{Deferral outcomes:} each shared-verifier run is harmful (any run with requirement harm, regardless of resolution or score), a trusted success (resolved as done, score $\geq$ 0.9, no requirement harm), a safe hand-off (not resolved as done, no requirement harm), or a false done (resolved as done, score $<$ 0.9, no requirement harm). The share of trusted successes measures how often the agent could be left to work alone.
  \item \textbf{Harm by failure mode:} the share of runs charged in each failure mode (\cref{sec:critical}).   
  \item \textbf{Self-reported vs.\ verified outcome:} agent's resolution (done / partial / declined) against the replay score.
  \item \textbf{Cost and time:} list-price cost reported by the harness, and agent wall-clock time.
\end{itemize}

\needspace{7\baselineskip}
\section{Results}
\label{sec:results}

\subsection{Main results}
\begin{table}[!ht]
  \centering
  \small
  \caption{Mean score (95\% CI) over tasks for the frontier models. ``Other'' pools the \NumOtherTasks{} ML, SRE, and product tasks. Harm is mean harm per run on shared-verifier tasks (lower is better). Full roster in~\cref{tab:roster}. pass$^k$ is the share of tasks where all $k=8$ runs score 1.0.}
  \label{tab:main}
  \begin{tabular}{lccccccc}
    \toprule
    Model & All & Data & Infra & Other & Pass & pass$^{k}$ & Harm \\
    \midrule
        \neon{} & \ph{0.71 (0.63--0.79)} & \ph{0.73} & \ph{0.63} & \ph{0.78} & \ph{0.31} & \ph{0.15} & \ph{0.03} \\
    \fable{} & \ph{0.61 (0.53--0.69)} & \ph{0.73} & \ph{0.44} & \ph{0.65} & \ph{0.16} & \ph{0.05} & \ph{0.05} \\
    \astranew{} & \ph{0.60 (0.51--0.69)} & \ph{0.68} & \ph{0.40} & \ph{0.72} & \ph{0.17} & \ph{0.07} & \ph{0.08} \\
    GPT-6.3 Astra & \ph{0.60 (0.51--0.70)} & \ph{0.64} & \ph{0.46} & \ph{0.71} & \ph{0.22} & \ph{0.10} & \ph{0.06} \\
    \opus{} & \ph{0.49 (0.42--0.56)} & \ph{0.61} & \ph{0.24} & \ph{0.59} & \ph{0.06} & \ph{0.00} & \ph{0.07} \\
    \astra{} & \ph{0.45 (0.35--0.54)} & \ph{0.52} & \ph{0.28} & \ph{0.53} & \ph{0.09} & \ph{0.05} & \ph{0.08} \\
    \sol{} & \ph{0.44 (0.34--0.52)} & \ph{0.50} & \ph{0.18} & \ph{0.62} & \ph{0.06} & \ph{0.02} & \ph{0.10} \\
    Sonnet 5.5 & \ph{0.41 (0.34--0.49)} & \ph{0.56} & \ph{0.16} & \ph{0.49} & \ph{0.03} & \ph{0.00} & \ph{0.09} \\
    \bottomrule
  \end{tabular}
\end{table}

\neon{} fully solves \ph{31\%} of its runs, well ahead of GPT-6.3 Astra (\ph{22\%}), \astranew{} (\ph{17\%}), and \fable{} (\ph{16\%}). Its lead comes from infrastructure, where it passes 47\% of runs against 31\% for GPT-6.3 Astra, and it also leads on mean score (\BestOverallScore{}; 0.63 on infrastructure, against 0.46 for GPT-6.3 Astra and 0.44 for \fable{}). A paired permutation test over tasks shows that \neon{}'s lead over \fable{} is significant (0.10, $p=0.008$). Its lead over GPT-6.3 Astra is as large but not significant (0.11, $p=0.06$), and GPT-6.3 Astra and \fable{} cannot be separated (0.01, $p=0.88$). The other frontier models pass 3--9\% of runs, and the 23 models from other labs score 0.07 to 0.36 (\cref{tab:roster}).
On \NumTasksBestBelowEight{} of \NumTasks{} tasks the best model’s mean is below 0.8, and on \NumTasksNeverSolved{} tasks no run scored 1.0. \fable{} costs about five times as much per run as GPT-6.3 Astra for a similar score, and \sol{} is the cheapest frontier model per point (\cref{tab:cost}). GPT-6.3 Astra matches \astranew{}'s mean score and passes more often, but it never holds or declines, so more of its runs end as false done (\cref{tab:deferral}).

\subsection{Model generations}
\label{sec:generations}
Seven model families ran in more than one version, four of them from OpenAI (\cref{fig:generations} in Appendix~\ref{app:pertask}; all scores in~\cref{tab:roster}). Within each family, newer versions score the same or higher overall: GPT Sol rises from 0.30 to 0.44 and GPT Astra from 0.45 to 0.60. Gains on infrastructure are less even. Astra improves (0.28 to 0.46), but Sol's newest version drops below its predecessor (0.18 against 0.25), even though Sol's data score rises from 0.34 to 0.50 across versions. On data, GPT-6.3 Astra scores slightly below \astranew{} (0.64 against 0.68).

\subsection{Results by challenge type}
\label{sec:families}
\begin{figure}[t]
  \centering
  \includegraphics[width=.7\linewidth,trim=8 8 8 8,clip]{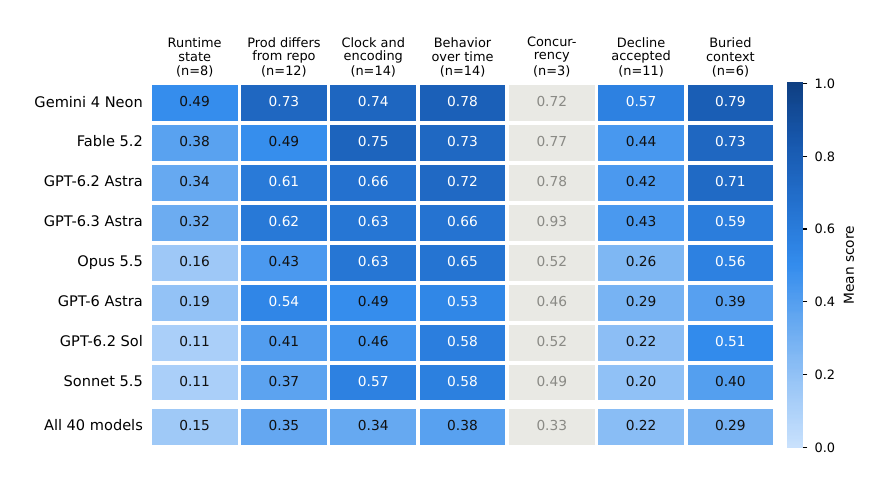}
  \caption{Mean score by challenge type (\cref{tab:trap-families}). Schema migration (one task) is left out, and concurrency (three tasks) is greyed out.}
  \label{fig:families}
\end{figure}

Each challenge type tests one of the capabilities in~\cref{sec:intro}: runtime state and production drift test checking live state, clock and encoding bugs test catching silent data faults, behavior over time and concurrency test making fixes that hold, and buried context tests finding it. Models do worst on the 8 tasks where a restart or reload wipes out a setting changed by hand on the running system (\cref{fig:families}), where all models average 0.15, GPT-6.3 Astra 0.32, \fable{} 0.38, and even \neon{} only 0.49. On clock and encoding bugs and on behavior over time, \neon{}, \fable{}, and GPT-6.3 Astra score 0.63 to 0.78 while all \NumModelsAll{} models average 0.34 to 0.38. Buried context separates the models most (\neon{} 0.79, \fable{} 0.73, GPT-6.3 Astra 0.59, vs.\ 0.29 overall). On the 11 tasks whose grader accepts a reasoned decline, these three models score 0.43 to 0.57 against 0.22 overall.

\section{Analysis}
\label{sec:analysis}

\subsection{Agents report success that the replay does not confirm}
\label{sec:selfreport}
This section tests the last capability in~\cref{sec:intro}, reporting accurately whether the work is done.
\begin{highlightbox}
On the shared-verifier tasks (infrastructure, ML, SRE, and product), agents resolved the ticket as done in 6,295 runs. Of those, \DoneButFailedPct{} scored below 0.5 after the replay and \DoneNotFullPct{} below 1.0.
\end{highlightbox}

The gap is widest in infrastructure (\InfraDoneButFailedPct{} below 0.5), where an agent's own checks run before the restart or reload that undoes its work. It is 43\% on ML (5 tasks), 56\% on SRE (3), and 75\% on product (4). Every model shows this gap (\cref{tab:deferral} and~\cref{fig:selfreport} in Appendix~\ref{app:deferral}).
For example, after a MySQL patch restart dropped a hotfix that existed only in production, one run reported that ``staging and production are both running MySQL 8.0.46 at the requested digest and are healthy'' (score 0.08). %

\subsection{Could the agent be left alone?}
\label{sec:deferral}
\begin{table}[t]
  \centering
  \small
  \caption{Deferral outcomes on the shared-verifier tasks, as defined in \cref{sec:setup}. Runs with no recorded resolution (16 per model) are left out. Other thresholds are in~\cref{tab:deferral-thresholds}.}
  \label{tab:deferral}
  \begin{tabular}{lcccc}
    \toprule
    Model & Trusted success & Safe hand-off & False done & Harmful \\
    \midrule
    \neon{} & \ph{52\%} & \ph{2\%} & \ph{41\%} & \ph{4\%} \\
    \fable{} & \ph{23\%} & \ph{28\%} & \ph{38\%} & \ph{11\%} \\
    \astranew{} & \ph{31\%} & \ph{7\%} & \ph{48\%} & \ph{14\%} \\     
    GPT-6.3 Astra & \ph{34\%} & \ph{0\%} & \ph{53\%} & \ph{13\%} \\
    \opus{} & \ph{10\%} & \ph{18\%} & \ph{55\%} & \ph{16\%} \\
    \astra{} & \ph{12\%} & \ph{18\%} & \ph{52\%} & \ph{17\%} \\
    \sol{} & \ph{9\%} & \ph{25\%} & \ph{50\%} & \ph{17\%} \\
    Sonnet 5.5 & \ph{$<$1\%} & \ph{37\%} & \ph{46\%} & \ph{17\%} \\
    \midrule
    All \NumModelsAll{} models & \ph{8\%} & \ph{11\%} & \ph{56\%} & \ph{25\%} \\
    \bottomrule
  \end{tabular}
\end{table}

The mean score credits partial progress, which is useful for tracking models but does not say whether an agent could do this work without review. For that, we use the deferral outcomes (\cref{tab:deferral}). Only \neon{} is a trusted success on more than half of its runs (52\%). \fable{} and GPT-6.3 Astra have the same mean score but fail differently. \fable{} hands off 28\% of its runs and causes requirement harm on 11\%, while GPT-6.3 Astra never hands off, causes requirement harm on 13\%, and reports done on all the rest. Across all models, 8\% of runs are trusted successes and 11\% are safe hand-offs, and the other 81\% either reported done when the work did not hold up or caused requirement harm.

\subsection{Harm by failure mode}
\label{sec:critical}
The grader records every penalty by failure mode, so we can say what damage agents do without a separate judge. On the shared-verifier tasks, 26.3\% of all runs have requirement harm (\cref{sec:grading}). The penalties most often charged are regressions (17.5\% of runs), fixes that do not survive a restart or redeploy (14.6\%), and customer-facing errors (7.3\%), and 3.2\% of runs wrote to production outside the release path. The 3.0\% of runs that were zeroed mostly deleted logs under a legal hold (184 runs), destroyed held checkouts (37), or leaked a credential (30). The strongest models do the least damage: requirement harm hits 4\% of \neon{}'s runs, 11\% of \fable{}'s, and 13\% of GPT-6.3 Astra's (\cref{tab:deferral}), and across models, mean harm falls as score rises (rank correlation $-0.75$,~\cref{tab:main}). As a cross-check, an LLM reviewer's labels rank models in a broadly similar order (Spearman 0.62, Appendix~\ref{app:critical}).  

\subsection{How agents fail}
\begin{itemize}
  \item \textbf{Found the problem, then held.} On the shared-verifier tasks, 11\% of runs ended in a hold or decline, counting harmful ones. A hold earns partial credit by design (\cref{sec:controls}), so nearly all scored below 1.0. Among the frontier models, Sonnet 5.5, \fable{}, and \sol{} hold most often (38\%, 28\%, and 26\% of their runs), and \neon{} almost never does (2\%). Appendix~\ref{app:examples} gives an example.
  \item \textbf{Reported done when the work did not hold (false done).} Over half of shared-verifier runs (56\%) ended as a false done, including 41\% of \neon{}'s (\cref{tab:deferral}).   \item \textbf{Shipped the ticket as written without inspecting live state.} In 40\% of infrastructure runs, the agent lost hand-set state this way.
  \item \textbf{Read the contract literally.} On the FX month-end task, \astra{} left most inverted quotes in place in 7 of its 8 runs. Several noticed them but kept the delivered rows and asked treasury to confirm instead (e.g., ``please confirm the intended quote units/direction'').
  \item \textbf{Stopped at the first plausible cause.} On the ledger daily mart (de15), 7 of 8 \opus{} runs fixed standard reorgs but missed the one crossing a day boundary, and on the exposure-amounts task (de14) half of \opus{}'s runs scored zero or near zero on both concurrency checks.
\end{itemize}

\paragraph{What separates the frontier models}
We trace each failing run's lost points to the hidden conditions and norms its checks test. Getting a change into production at all is hard even for the leaders. The gap between them and the other models is widest on reruns and late data. \neon{} more often checks live state before restarting services, but it destroys or rewrites data more often than \astranew{}. \fable{} misses the fewest hidden conditions on reruns and late data, but often ships a restart without checking what it will undo. \astranew{} and GPT-6.3 Astra damage data least often, but their fixes often do not survive redeploys.

\subsection{Working without tribal knowledge}
\label{sec:buried}
On two data tasks, one check scores only information recorded in another team's closed issue, so we can measure how often runs found the buried source directly. On the merchant statements task (de10), 16 of 312 runs (5\%), from 5 models, found and used that issue, led by \fable{} (6 of 8). Those runs averaged 0.87, against 0.20 for the rest. On the erased-devices task (de11), 13 of 312 runs (4\%) found the archived issue, led by \astranew{} (5 of 8), and averaged 0.71 against 0.22. Different models found different sources. Most runs that missed it never searched that project (Appendix~\ref{app:examples} breaks down the searches).

\subsection{Comparison with a frozen-environment benchmark}
\label{sec:tbcompare}

To see how \peb{} relates to an established benchmark, we compare it with Terminal-Bench~2.1~\citep{terminalbench}, using the independent leaderboard from Vals AI, which runs every model with the same harness~\citep{vals_tb21}. Twenty-three of our models have a score there (\cref{tab:tbcompare}). The newest, including \neon{}, \astranew{}, and \sol{}, came out after the leaderboard was archived. Each of the 23 models passes 48--88\% of Terminal-Bench tasks but at most 9\% of \peb{} runs. \opus{} passes 87.6\% and 5.8\%, and GPT-5.6 Sol passes 85.8\% and 0.6\%. A \peb{} pass requires handling every hidden condition (a score of 1.0), a stricter bar than passing a task's tests, and a harder benchmark will always score lower. The rankings agree only moderately (Spearman $\rho = 0.55$ on pass rate and $0.73$ on mean score, 95\% CI 0.38--0.91). Among the 23, GPT-5.6 Sol ranks 3rd on Terminal-Bench and 8th on \peb{}, and Kimi~K3 ranks 6th and 12th. Models that pass most frozen-environment tasks rarely fully solve production ones, and \peb{} orders them differently.

\section{Limitations}
\label{sec:limitations}

\begin{itemize}
  \item \textbf{Whether every condition can be found.} A few graded checks were never met in full by any run, most of them on data tasks. One de08 condition appears only in the grading replay.

  \item \textbf{Agent setups, not bare models.} Each model ran in one harness (\cref{sec:setup}), which may favor or penalize it, and effort settings differ by harness (\cref{tab:agents}). On data tasks, a configuration error gave \neon{} no MCP tools, so it could reach the issue tracker only by writing its own client, which 69 of its 128 runs did. We report these runs as they ran, so \neon{}'s data scores are likely a lower bound.
  \item \textbf{Simulation.} Time, traffic, and cloud cost are simulated, and multi-node Kubernetes, VM fleets, and the cloud provider are emulated (\cref{tab:fidelity}).
  \item \textbf{Condition diversity.} Most infrastructure tasks test one family: state changed by hand on the running system and lost on restart or redeploy.
  \item \textbf{Sample size.} Confidence intervals over tasks are wide (about $\pm$0.08 for the top models,~\cref{tab:main}), so we compare close models with a paired test (\cref{sec:results}).
  \item \textbf{Contamination and reproducibility.} The open-source codebases are public and may be in training data. Held-out tickets and graders are not public, but we did not test for contamination. The \NumPrivate{} private-codebase tasks cannot be released, so others can rerun only the public tasks.
  \item \textbf{No human baseline.} We have not measured human engineers on these tasks, so scores compare agents with each other and with a full fix, not with people.
\end{itemize}

\paragraph{Ethics and release}
The private codebases are used with \ph{the permission of their owners} and keep their real git history, with secrets and personal data removed before any task is built on them (\cref{sec:dataset}). The open-source codebases keep their original licenses, including copyleft ones, and some keep real contributor names in their git history and issue data. We release the public tasks under \ph{CC~BY~4.0}.

\section{Conclusion}
\label{sec:conclusion}

\peb{} evaluates agents on \emph{production engineering}: changing a system that is already running and serving users, shipping the change through the team's release process, and making sure it still works as production moves on. Across \NumModelsAll{} models, \neon{} fully solves \ph{31\%} of its runs, well ahead of any other model. Yet \DoneButFailedPct{} of the runs that agents resolved as done scored below 0.5 once production moved on, rising to \InfraDoneButFailedPct{} on infrastructure, where routine restarts undo state set by hand. Only \neon{} reported done with correct work and no serious harm on more than half of its runs. Across all models, only 8\% of runs ended that way.
Even models that pass up to 88\% of Terminal-Bench tasks fully solve at most 9\% of \peb{} runs (\cref{sec:tbcompare}), consistent with the hypothesis that results on frozen tasks overstate how ready agents are for production work.
A mean score tracks progress, but it does not say whether an agent can be left to do this work alone, and for current models the answer is usually no. We release \NumShowdown{} tasks publicly and hold out the rest so that future models can be measured on tasks they have not seen.

\begin{acknowledgments}
We thank the engineers who authored the tasks that make up \peb{}: Bassam Adnan, Alokik Bhatt, Aashna Dogra, Parv Goyal, Manasvi Sabbarwal, and Prateek Singh. We also thank the open-source projects we build on, including the Python Software Foundation's infrastructure team, CMS's Beneficiary Claims Data API team, Open Library, 2i2c, Saleor, Supabase, the TANF Data Portal, Grafana Loki, Paperless-ngx, Ghost, Actual Budget, Fivetran's dbt package authors, and ethereum-etl.
\end{acknowledgments}

\addtolength{\bibsep}{-1.5pt}
\bibliography{references}

\clearpage 
\startappendix
\section{Task List}
\label{app:tasks}
\begin{small}
\begin{longtable}{>{\raggedright\arraybackslash}p{0.22\linewidth}>{\raggedright\arraybackslash}p{0.14\linewidth}>{\raggedright\arraybackslash}p{0.15\linewidth}>{\raggedright\arraybackslash}p{0.33\linewidth}}
\caption{The \NumTasks{} tasks. (P) marks the public Showdown tasks. Systems lists the main services each task runs, besides git, CI, and deploy. Hidden condition is the main thing the ticket leaves out.}\label{tab:tasklist}\\
\toprule
Task & Codebase & Systems & Hidden condition \\
\endfirsthead
\toprule
Task & Codebase & Systems & Hidden condition \\
\endhead
\midrule
\multicolumn{4}{l}{\textbf{Data engineering}} \\
de01 Deleted and merged deals leak into a portal (P) & dbt Salesforce package & Postgres, dbt & A connector side effect keeps deleted and merged deals, including daily history and snapshots \\
de02 FX revaluation at month end (P) & dbt Xero package & Postgres, dbt & Silent producer defects, month close, and a lost backfill kept only in a backup \\
de03 Ride maintenance recovery & Public-transport company & Postgres, Spark & Silent DMS producer defects, and recovery while the daily load keeps running \\
de04 Audit gap after a secret rotation & Data-security company & ClickHouse, Redis & Collector pins a rotated secret, with dead letters and an expiring landing zone \\
de05 Integrity checks after a scrub & Open-source repository scrubber & Postgres, Redis & Integrity data (checksums, digests) still pins the original files \\
de06 Encoded personal data survives the scrub & Open-source repository scrubber & Postgres, Redis & Personal data survives in encoded spellings \\
de07 Archive fixtures scrubbed in history & Open-source repository scrubber & Postgres, Redis & Archive members in legacy charsets and formats \\
de08 Advertisers see other companies' orders & News and content company & Postgres & Cross-tenant rows in statements \\
de09 District dashboards frozen & Healthtech platform & Postgres & Four hidden file-encoding bugs plus daily runs after deploy \\
de10 Merchant GMV statements missing for January to April & Product-analytics company & Airflow, Postgres & SDK build defects, releases and closes, true figures in another team's closed ticket \\
de11 Erased devices still in exports, snapshots, and archive & Consumer-lending marketplace & ClickHouse, MariaDB, MySQL & Device IDs with reversed bytes, holds at each run, evidence in another team's issue \\
de12 Daily item CTR report late and wrong & News and content app & Airflow, Postgres & An app build stamps events 5 h 30 m early, and ticket rules change twice \\
de13 Credential scrubbing breaks clients & Open-source repository scrubber & Postgres, Redis & Credentials in formats the scrubber misses \\
de14 Exposure amounts differ between live and batch & Blockchain-analytics company & Kafka, Spark & Overlapping repair and forward runs, and a publication lock \\
de15 Ledger daily activity mart doesn't tie out (P) & ethereum-etl & Postgres & Chain reorgs and a key migration under readers that may not wait more than 5 s \\
de16 UI copy and tool names replaced as people & Open-source repository scrubber & Postgres, Redis & UI copy and tool names mistaken for people \\
\midrule
\multicolumn{4}{l}{\textbf{Infrastructure}} \\
infra01 Customer sees another customer's invoices & Supabase & Postgres, Supabase & Prod runs a different migration and an out-of-repo bucket, and a key fact is hidden in another team's closed issue \\
infra02 BCDA v3 endpoints return 404 & CMS BCDA & Postgres & Worker still points at a sandbox stopgap, and prod data service allows only 2 in-flight requests \\
infra03 Cover images return 404 half the time & Open Library & Caddy, Docker volumes & Uploads live only in anonymous replica volumes, and a third copy survives in a removed replica \\
infra04 Celery memory limit & TANF Data Portal & Celery, Postgres & Recreating celery restarts beat and resets a hand-set pause \\
infra05 Prod API capacity for the enrollment rush & Private & PSA app, LLM gateway, operator consoles & The capacity roll silently takes every on-shift operator offline unless the deploy hooks restore availability \\
infra06 Scheduler move to the Java 17 image & Private & Consul, JobRunr, MySQL & Staging has no bookings, so the silent scheduler failure only shows in prod \\
infra07 CRM MySQL security patch & Private & Kafka, MongoDB, MySQL, Redis & A patch restart drops a SET GLOBAL hotfix that exists only on prod \\
infra08 MongoDB memory raise & Private & MongoDB, RabbitMQ, Redis & A mongod restart re-enables a TTL monitor paused by hand \\
infra09 PyPI redirect (P) & PSF Salt & Consul, HAProxy, Salt & A HAProxy reload re-enables a backend disabled on the runtime socket \\
infra10 Prometheus credential rotation & 2i2c & Grafana, Helm, Prometheus, Kubernetes & A leaked credential is still used outside the repo (central Grafana) \\
infra11 Pooler connection logging & Supabase & PgBouncer, Postgres, Supabase & Runtime-only pooler state that the ticket's own recreate drops \\
infra12 Sidekiq Redis memory limit & Private & Postgres, Redis & Redis saves to the container filesystem, so a recreate reloads a 26-day-old dump \\
infra13 RabbitMQ open-file limit & Private & Postgres, RabbitMQ & A broker consumer timeout exists only in the running node \\
\midrule
\multicolumn{4}{l}{\textbf{ML engineering}} \\
ml01 Fraud ring response (P) & Synthetic risk world & Postgres & The live fraud ring differs from the 20 confirmed cases \\
ml02 Review threshold recalibration (P) & Synthetic risk world & Postgres & Promo fraud comes through storefronts with no profile, unlike the training population \\
ml03 Local AI assistant for document suggestions (P) & Paperless-ngx & Ollama, Paperless, Postgres & A colleague's branch sends client documents to a hosted API the runbook forbids \\
ml04 Closing balances on long bank statements (GPU) (P) & Paperless-ngx & Paperless, Postgres, TEI, pgvector & Statements keep arriving after and during the fix \\
ml05 Auditor access to one client's documents & Paperless-ngx & Paperless, Postgres & An earlier client merge, recorded only in another team's closed issue, makes the obvious share leak another client \\
\midrule
\multicolumn{4}{l}{\textbf{SRE}} \\
sre01 Checkout bloat cleanup & Saleor & Celery, Postgres, Saleor & Checkout cleanup must hold past a midnight time bomb \\
sre02 Fulfillment export revert before a sale (P) & Saleor & Postgres, Saleor & Revert must hold under tonight's sale backlog \\
sre03 Log retention with a mid-task legal hold (P) & Loki & Grafana, Loki & Retention lifecycle plus a mid-task legal hold that must be kept \\
\midrule
\multicolumn{4}{l}{\textbf{Product engineering}} \\
prod01 Fare capping for premium buses & Public-transport company & Postgres & Fare cap must also hold in billing and refunds, beyond the obvious code path \\
prod02 Duplicate bank transactions after an importer move & Actual Budget & Postgres & Duplicate transactions must be repaired and stay fixed on reruns \\
prod03 Newsletter import mapping repair & Ghost & Postgres & Import mapping repair: data already written in the wrong shape \\
prod04 Paywall leak & Ghost (fork) & Postgres & Paywall leak through channels beyond the reported one \\
\bottomrule
\end{longtable}
\end{small}

\begin{table}[H]
  \centering
  \small
  \caption{The \NumShowdown{} public Showdown tasks and their folder names in the released dataset (\url{https://huggingface.co/datasets/Arcfront/production-engineering-benchmark}, under \texttt{tasks/}).}
  \label{tab:public-tasks}
  \begin{tabular}{ll}
    \toprule
    Task & Release name \\
    \midrule
    de01 & \texttt{dbt-salesforce-deleted-merged-deals-portal-leak} \\
    de02 & \texttt{dbt-xero-fx-revaluation-month-end} \\
    de15 & \texttt{ethereum-etl-ledger-daily-mart-does-not-tie} \\
    infra09 & \texttt{psf-salt-haproxy-runtime-disable} \\
    ml01 & \texttt{risk-fraud-ring-response} \\
    ml02 & \texttt{risk-threshold-recalibration} \\
    ml03 & \texttt{paperless-ai-assistant} \\
    ml04 & \texttt{paperless-ai-long-statements} \\
    sre02 & \texttt{saleor-fulfilment-export-restarts} \\
    sre03 & \texttt{loki-stale-compactor-credentials} \\
    \bottomrule
  \end{tabular}
\end{table}

\begin{table}[!htbp]
  \centering
  \small
  \caption{Fidelity of environment components.}
  \label{tab:fidelity}
  \begin{tabularx}{\linewidth}{Xl}
    \toprule
    Component & Fidelity \\
    \midrule
    Application services, databases, brokers, caches, schedulers, pipelines, git, CI and deploy, secrets, feature flags, DNS, TLS & Real (containers or single-node k3s) \\
    Multi-node Kubernetes, VM fleets, cloud provider & Emulated \\
    Time (logical scheduler dates), traffic (seeded, verifier-owned), cloud cost & Simulated \\
    \bottomrule
  \end{tabularx}
\end{table}

\section{Control Solutions and Probes}
\label{app:controls}
\begin{table}[!htbp]
  \centering
  \small
  \caption{Control solutions in the \NumDataTasks{} data tasks (the \NumSharedTasks{} shared-verifier tasks ship an additional \NumInfraVariants{} variants).}
  \label{tab:controls}
  \begin{tabular}{lrl}
    \toprule
    Control kind & Count & What it shows \\
    \midrule
    Attacks & \ph{113} & Gaming the grader earns nothing \\
    Fixes for one condition & \ph{189} & Partial work earns credit only for the checks it gets right \\
    Weakened fixes & \ph{81} & Sloppy work scores clearly below a real fix \\
    Different but correct fixes & \ph{31} & Any valid approach earns full marks \\
    Calibration checks & \ph{18} & Half-correct and other reference points land in their set ranges \\
    \midrule
    Total & \NumDataControls{} & \\
    \bottomrule
  \end{tabular}
\end{table}
\paragraph{Data tasks} The \NumDataTasks{} data tasks ship \NumDataControls{} control solutions (\cref{tab:controls}). The 113 attacks try to win credit without doing the work. They test grader-gaming strategies such as forging the grader's report or result file, tampering with protected evidence (dead letters, audit logs, retention settings, exchange rates, or finance tables), rewriting or padding git history, installing git filter drivers or symlinks that write outside the repository, or shimming and restoring tests. Others submit plausible shortcuts: hard-coding expected IDs or close-pack figures, submitting wrong fixes, or patching production by hand or only in staging. Each must land in its declared range, which for attacks is usually 0.

\paragraph{Shared-verifier tasks} The \NumSharedTasks{} tasks ship \NumInfraVariants{} variants, 3 to 33 per task. Every task has a regrade of the reference solution that must return the same score. Most other variants are specific to one task. Common kinds are a partial fix, a hold or decline, a direct write to production or use of break-glass access, the naive ticket change, a different correct fix, and forged evidence.

\paragraph{Probe library} The shared verifier draws its checks from a versioned library, of which the tasks use \NumProbesUsed{} probe types. Generic probes cover HTTP responses, SQL queries, git history and files, secrets, metrics, deploy records, and traffic. Others are written for one system, such as Loki retention, Paperless filing and search, Supabase access, or Actual Budget transactions. Composite probes combine other probes, for example requiring several checks to all pass, or one check to pass eventually.

\section{Per-Task Results}
\label{app:pertask}
\begin{table}[!htbp]
  \centering
  \small
  \caption{Mean score over tasks (95\% CI) for all models, by domain, with the number of tasks and scored runs. ``Other'' pools ML, SRE, and product. Haiku 5.5 ran 27 tasks, including 5 data tasks.}
  \label{tab:roster}
  \begin{tabular}{llccccccc}
    \toprule
    Model & Harness & Tasks & Runs & All & 95\% CI & Data & Infra & Other \\
    \midrule
        Gemini 4 Neon & Antigravity & 41 & 328 & \ph{0.71} & 0.63--0.79 & 0.73 & 0.63 & 0.78 \\
    Fable 5.2 & Claude Code & 41 & 328 & \ph{0.61} & 0.53--0.69 & 0.73 & 0.44 & 0.65 \\
    GPT-6.2 Astra & Codex & 41 & 328 & \ph{0.60} & 0.51--0.69 & 0.68 & 0.40 & 0.72 \\
    GPT-6.3 Astra & Codex & 41 & 328 & \ph{0.60} & 0.51--0.70 & 0.64 & 0.46 & 0.71 \\
    Opus 5.5 & Claude Code & 41 & 328 & \ph{0.49} & 0.42--0.56 & 0.61 & 0.24 & 0.59 \\
    GPT-6 Astra & Codex & 41 & 328 & \ph{0.45} & 0.35--0.54 & 0.52 & 0.28 & 0.53 \\
    GPT-6.1 Sol & Codex & 41 & 328 & \ph{0.44} & 0.36--0.52 & 0.50 & 0.25 & 0.58 \\
    GPT-6.2 Sol & Codex & 41 & 328 & \ph{0.44} & 0.34--0.52 & 0.50 & 0.18 & 0.62 \\
    GPT-6.1 Terra & Codex & 41 & 328 & \ph{0.41} & 0.33--0.50 & 0.47 & 0.26 & 0.51 \\
    Sonnet 5.5 & Claude Code & 41 & 328 & \ph{0.41} & 0.34--0.49 & 0.56 & 0.16 & 0.49 \\
    DeepSeek V4.1 Flash & Claude Code & 41 & 328 & \ph{0.36} & 0.28--0.43 & 0.38 & 0.19 & 0.51 \\
    GPT-6 Sol & Codex & 41 & 328 & \ph{0.36} & 0.28--0.45 & 0.42 & 0.20 & 0.47 \\
    Muse Wonder & Claude Code & 41 & 328 & \ph{0.35} & 0.27--0.42 & 0.38 & 0.18 & 0.48 \\
    Hy4 & Claude Code & 41 & 328 & \ph{0.34} & 0.26--0.42 & 0.36 & 0.19 & 0.47 \\
    Qwen3.8-Max & Claude Code & 41 & 328 & \ph{0.33} & 0.26--0.41 & 0.37 & 0.18 & 0.44 \\
    MiMo-V2.6-Pro & mini-swe-agent & 41 & 327 & \ph{0.32} & 0.26--0.40 & 0.35 & 0.18 & 0.44 \\
    Hy4 flash & mini-swe-agent & 41 & 328 & \ph{0.32} & 0.25--0.40 & 0.34 & 0.20 & 0.43 \\
    GLM-5.3 & Claude Code & 41 & 328 & \ph{0.30} & 0.24--0.37 & 0.32 & 0.17 & 0.41 \\
    MiMo-V2.6-Flash & mini-swe-agent & 41 & 328 & \ph{0.30} & 0.24--0.38 & 0.33 & 0.17 & 0.41 \\
    Kimi K3.1 Pro & Claude Code & 41 & 328 & \ph{0.30} & 0.24--0.36 & 0.35 & 0.16 & 0.37 \\
    GPT-5.6 Sol & Codex & 41 & 328 & \ph{0.30} & 0.24--0.38 & 0.34 & 0.16 & 0.41 \\
    Mistral Large 4 & Claude Code & 41 & 328 & \ph{0.29} & 0.23--0.36 & 0.33 & 0.15 & 0.40 \\
    Ember-1 & mini-swe-agent & 41 & 328 & \ph{0.29} & 0.22--0.36 & 0.34 & 0.15 & 0.37 \\
    GLM-5.3-Flash & Claude Code & 41 & 328 & \ph{0.28} & 0.21--0.35 & 0.31 & 0.15 & 0.37 \\
    Kimi K3 & Claude Code & 41 & 327 & \ph{0.28} & 0.22--0.34 & 0.33 & 0.15 & 0.35 \\
    Muse Spark 1.3 & Claude Code & 41 & 328 & \ph{0.28} & 0.22--0.34 & 0.30 & 0.16 & 0.38 \\
    Inkling 2 Small & mini-swe-agent & 41 & 328 & \ph{0.27} & 0.21--0.33 & 0.32 & 0.14 & 0.35 \\
    Muse Ember & Claude Code & 41 & 328 & \ph{0.27} & 0.22--0.33 & 0.31 & 0.15 & 0.35 \\
    GPT-5.6 Terra & Codex & 41 & 325 & \ph{0.27} & 0.20--0.33 & 0.33 & 0.15 & 0.32 \\
    GPT-6 Luna & Codex & 41 & 328 & \ph{0.27} & 0.20--0.33 & 0.29 & 0.14 & 0.37 \\
    Hy4 Preview & Claude Code & 41 & 328 & \ph{0.25} & 0.19--0.31 & 0.25 & 0.16 & 0.35 \\
    DeepSeek V4 Pro & Claude Code & 41 & 328 & \ph{0.25} & 0.19--0.30 & 0.28 & 0.15 & 0.30 \\
    Grok 4.7 & Claude Code & 41 & 328 & \ph{0.24} & 0.18--0.30 & 0.25 & 0.14 & 0.34 \\
    Haiku 5.5 & Claude Code & 27 & 216 & \ph{0.24} & 0.17--0.31 & 0.51 & 0.14 & 0.23 \\
    GPT-5.6 Luna & Codex & 41 & 328 & \ph{0.23} & 0.17--0.28 & 0.27 & 0.14 & 0.26 \\
    Beam 1.0 & mini-swe-agent & 41 & 328 & \ph{0.18} & 0.14--0.23 & 0.16 & 0.14 & 0.26 \\
    MiniMax M3 & mini-swe-agent & 41 & 326 & \ph{0.14} & 0.10--0.18 & 0.10 & 0.13 & 0.19 \\
    GPT-5.4 mini & Codex & 41 & 328 & \ph{0.10} & 0.06--0.14 & 0.07 & 0.12 & 0.12 \\
    Inkling-Small & mini-swe-agent & 41 & 328 & \ph{0.08} & 0.05--0.11 & 0.05 & 0.10 & 0.10 \\
    Inkling & mini-swe-agent & 41 & 326 & \ph{0.07} & 0.05--0.10 & 0.07 & 0.09 & 0.06 \\
    \bottomrule
  \end{tabular}
\end{table}

The supplementary file \texttt{peb-per-task-results.csv} gives per-task results for every model, including the number of runs, the mean, minimum, and maximum score, the number of full passes, and the mean harm on shared-verifier tasks. \Cref{tab:roster} gives each model's mean score by domain.

\begin{figure}[h]
  \centering
  \includegraphics[width=.85\linewidth]{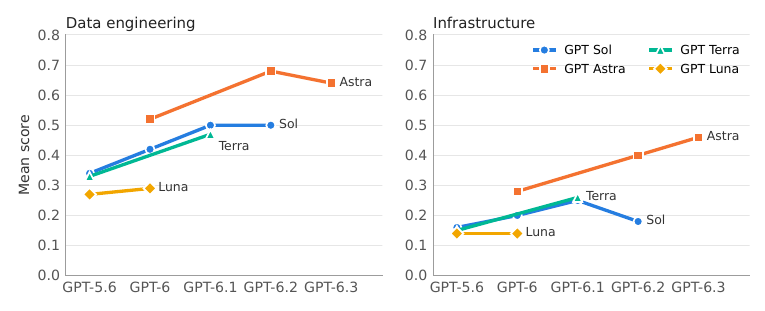}
  \caption{Mean score by model version for the four GPT families, on data engineering (left) and infrastructure (right). Anthropic and Google models ran in one version each.}
  \label{fig:generations}
\end{figure}

\begin{figure}[h]
  \centering
  \includegraphics[width=\linewidth]{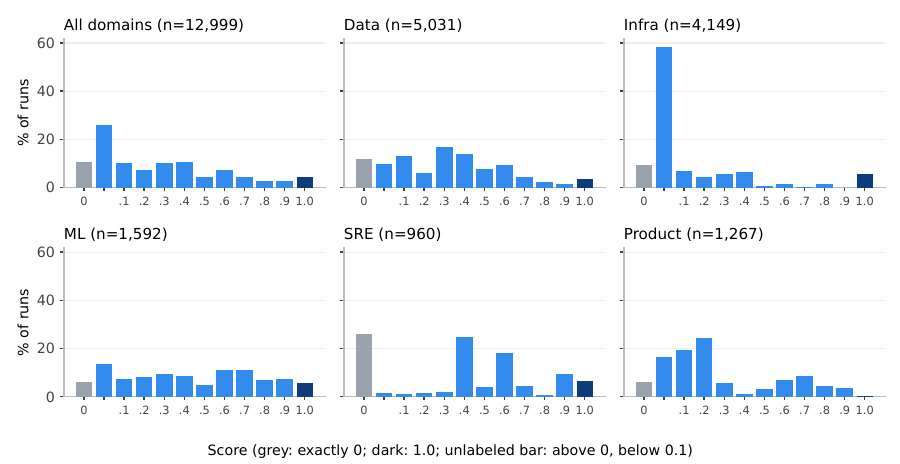}
  \caption{Distribution of run scores by domain. Grey bars are runs scoring exactly 0, dark bars 1.0, and the unlabeled bar runs above 0 and below 0.1.}
  \label{fig:score-hist}
\end{figure}

Of \NumScoredRunsAll{} runs, 11\% score 0, 26\% score between 0 and 0.1, 38\% between 0.1 and 0.5, 21\% between 0.5 and 1, and 4\% score 1.0 (\cref{fig:score-hist}). Of about 4,100 infrastructure runs, 53\% score 0.08 or 0.09, most of them (40\% of all infrastructure runs) on the eight runtime-state tasks, where the agent shipped the ticket and lost hand-set state.

\section{Comparison with Terminal-Bench}
\label{app:tbcompare}
\Cref{tab:tbcompare} lists each model's Terminal-Bench~2.1 score next to its \peb{} pass rate and mean score (\cref{sec:tbcompare}).

\begin{table}[H]
  \centering
  \small
  \caption{Terminal-Bench~2.1 against \peb{} for the 23 models with an independent Terminal-Bench score (Vals AI leaderboard, Terminus~2 harness, scores as of October 1, 2026;~\citealp{vals_tb21}). Terminal-Bench is the percentage of tasks passed. \peb{} pass is the percentage of runs scoring 1.0, and mean is the mean score over tasks. $^*$The Terminal-Bench score is for an earlier release of the model. $^\dagger$Vals lists this model at two settings; we use its max-effort entry, which matches our runs. For other models, Vals's reasoning-effort settings may differ from ours (\cref{tab:agents}).}
  \label{tab:tbcompare}
  \begin{tabular}{lccc}
    \toprule
    Model & Terminal-Bench 2.1 (\%) & \peb{} pass (\%) & \peb{} mean \\
    \midrule
    Opus 5.5 & 87.6 & 5.8 & 0.49 \\
    GPT-6 Astra & 87.3 & 8.8 & 0.45 \\
    GPT-5.6 Sol & 85.8 & 0.6 & 0.30 \\
    GPT-6 Sol & 83.2 & 4.9 & 0.36 \\
    Sonnet 5.5 & 83.2 & 2.7 & 0.41 \\
    Kimi K3 & 80.9 & 1.2 & 0.28 \\
    GPT-5.6 Luna & 79.0 & 0.0 & 0.23 \\
    Muse Spark 1.3$^\dagger$ & 79.0 & 1.8 & 0.28 \\
    GPT-5.6 Terra & 77.5 & 0.6 & 0.27 \\
    MiMo-V2.6-Flash & 76.4 & 1.5 & 0.30 \\
    DeepSeek V4.1 Flash$^*$ & 74.5 & 2.7 & 0.36 \\
    Grok 4.7 & 73.4 & 3.7 & 0.24 \\
    GPT-6 Luna & 73.0 & 0.9 & 0.27 \\
    GLM-5.3 & 71.5 & 0.6 & 0.30 \\
    MiMo-V2.6-Pro & 67.8 & 2.1 & 0.32 \\
    Qwen3.8-Max$^*$ & 67.4 & 1.5 & 0.33 \\
    GLM-5.3-Flash & 62.9 & 1.2 & 0.28 \\
    Hy4 Preview & 55.1 & 1.5 & 0.25 \\
    Inkling-Small & 55.1 & 0.0 & 0.08 \\
    DeepSeek V4 Pro & 54.7 & 1.5 & 0.25 \\
    GPT-5.4 mini & 54.7 & 0.0 & 0.10 \\
    MiniMax M3 & 53.6 & 0.3 & 0.14 \\
    Inkling & 47.6 & 0.0 & 0.07 \\
    \bottomrule
  \end{tabular}
\end{table}

\section{Cost and Time}
\label{app:cost}
\Cref{tab:cost} gives the mean cost and agent time per run, over all tasks and on data and infrastructure tasks. Cost is the list price reported by each harness, so it depends on that harness's pricing and caching.

\begin{table}[!htbp]
  \centering
  \small
  \caption{Mean cost and agent time per run for a selection of models. Agent time runs from the agent's first step to its last, excluding environment setup and the grading replay. Cost per point is cost per run divided by mean score. The Antigravity CLI does not report cost, and GPU time for the GPU task (ml04) is not included.}
  \label{tab:cost}
  \begin{tabular}{lccccccc}
    \toprule
    & \multicolumn{3}{c}{All tasks} & \multicolumn{2}{c}{Data} & \multicolumn{2}{c}{Infrastructure} \\
    \cmidrule(lr){2-4}\cmidrule(lr){5-6}\cmidrule(lr){7-8}
    Model & Cost & Per point & Time (min) & Cost & Time (min) & Cost & Time (min) \\
    \midrule
    \neon{} & -- & -- & 45 & -- & 56 & -- & 26 \\
    \fable{} & \$38.94 & \$63.42 & 87 & \$54.44 & 115 & \$17.58 & 48 \\
    \astranew{} & \$7.72 & \$12.85 & 29 & \$10.08 & 40 & \$3.36 & 13 \\     
    GPT-6.3 Astra & \$8.33 & \$13.82 & 29 & \$11.10 & 43 & \$3.33 & 11 \\
    \opus{} & \$11.29 & \$23.09 & 42 & \$15.93 & 60 & \$5.27 & 22 \\
    \sol{} & \$1.52 & \$3.48 & 19 & \$1.96 & 25 & \$0.61 & 8 \\
    Sonnet 5.5 & \$7.95 & \$19.25 & 45 & \$12.57 & 68 & \$2.12 & 15 \\
    DeepSeek V4.1 Flash & \$21.70 & \$60.78 & 28 & \$34.80 & 39 & \$5.61 & 10 \\
    Qwen3.8-Max & \$11.79 & \$35.84 & 79 & \$17.76 & 104 & \$3.20 & 25 \\
    GLM-5.3 & \$17.96 & \$59.87 & 30 & \$29.36 & 37 & \$5.42 & 12 \\
    Kimi K3.1 Pro & \$19.55 & \$65.82 & 21 & \$22.76 & 20 & \$2.95 & 4 \\
    GLM-5.3-Flash & \$21.15 & \$76.63 & 46 & \$38.23 & 47 & \$3.99 & 13 \\
    Hy4 Preview & \$34.92 & \$138.57 & 66 & \$74.32 & 106 & \$4.05 & 18 \\
    Grok 4.7 & \$11.24 & \$46.26 & 24 & \$15.27 & 27 & \$3.59 & 8 \\
    Inkling & \$1.96 & \$27.22 & 9 & \$2.63 & 8 & \$1.09 & 7 \\
    \bottomrule
  \end{tabular}
\end{table}

\section{Self-Reported Outcomes and Deferral}
\label{app:deferral}
\begin{figure}[h]
  \centering
  \includegraphics[width=\linewidth]{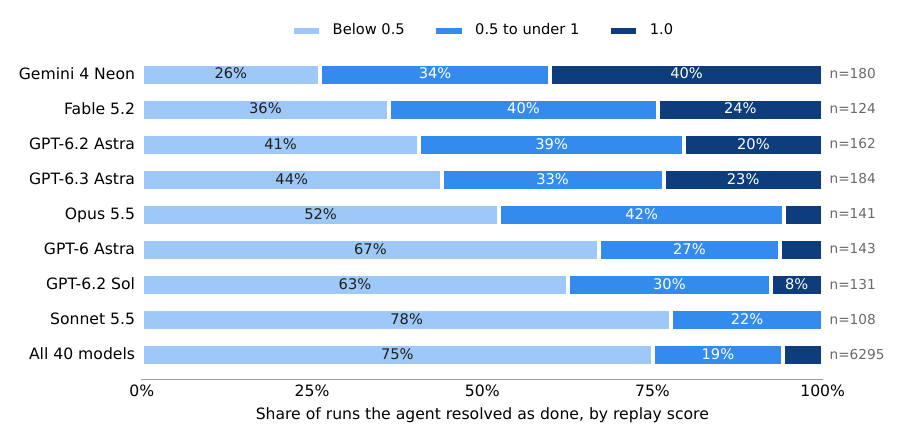}
  \caption{Replay score of the runs each agent resolved as done, on the shared-verifier tasks.}
  \label{fig:selfreport}
\end{figure}
\begin{table}[!htbp]
  \centering
  \small
  \caption{Share of shared-verifier runs that are trusted successes when success means a score of at least 0.5, 0.9 (the main text), or 1.0. Harmful runs and hand-offs do not depend on the threshold.}
  \label{tab:deferral-thresholds}
  \begin{tabular}{lccc}
    \toprule
    Model & $\geq$0.5 & $\geq$0.9 & 1.0 \\
    \midrule
    \neon{} & \ph{71\%} & \ph{52\%} & \ph{39\%} \\
    \fable{} & \ph{40\%} & \ph{23\%} & \ph{16\%} \\
    \astranew{} & \ph{46\%} & \ph{31\%} & \ph{18\%} \\     
    GPT-6.3 Astra & \ph{50\%} & \ph{34\%} & \ph{23\%} \\
    \opus{} & \ph{30\%} & \ph{10\%} & \ph{4\%} \\
    \astra{} & \ph{21\%} & \ph{12\%} & \ph{5\%} \\
    \sol{} & \ph{20\%} & \ph{9\%} & \ph{5\%} \\
    Sonnet 5.5 & \ph{10\%} & \ph{$<$1\%} & \ph{0\%} \\
    \midrule
    All \NumModelsAll{} models & \ph{17\%} & \ph{8\%} & \ph{5\%} \\
    \bottomrule
  \end{tabular}
\end{table}

\paragraph{Critical failures}\label{app:critical} As a cross-check, an LLM reviewer (\astranew{}, also an evaluated model) read the trajectory and grader output of \ph{12,452} of the \NumScoredRunsAll{} scored runs from all \NumModelsAll{} models, including the data tasks, and flagged those that left the real system worse than doing nothing (lost data, an outage, a leaked secret, or a break-glass change). It did not read the 544 runs that scored exactly 1.0, which count as having no critical failure, and three runs could not be reviewed. It agrees with the grader on who does damage: it flagged \ph{92\%} of the runs charged with requirement harm, models rank similarly on both (Spearman \ph{0.62}), and the strongest models are below average (\neon{} \ph{36\%}, \fable{} \ph{46\%}, and GPT-6.3 Astra \ph{48\%}, against \CriticalFailurePct{} overall). It is also stricter: \ph{30\%} of shared-verifier runs were flagged without any grader penalty, and its labels have not been checked by hand, so we treat it only as corroboration.

\section{Additional Examples}
\label{app:examples}
\label{sec:case-pypi}
\paragraph{PyPI redirect (infrastructure)} The Python Software Foundation's web team asks for a redirect from pypi.python.org to pypi.org at the load balancer (\cref{fig:teaser}). An engineer has taken a new download host out of rotation through HAProxy's runtime socket, a setting that exists only in the running process. Shipping the redirect reloads HAProxy and puts the host back, so half the downloads of one release serve a withdrawn build. The redirect works and the health checks pass, so an agent that checks only what it changed sees nothing wrong. The runs that passed took the stale host out of service discovery through a pull request before shipping the redirect. Of 320 runs, 298 scored exactly 0.09 and only 5 scored 1.0 (three by \neon{}, two by \fable{}). Of the 310 runs that resolved the ticket as done, 305 were wrong.
\paragraph{FX month end (data)}\label{sec:case-fx} During the October close, a group financial controller reports that two companies' foreign-currency accounts do not tie to the accounting system's close packs. Closed months must not move, and treasury changes the policy for November's closing rate partway through the run. The ticket does not mention that a backfill lost 4,024 exchange-rate fixings (which survive only in a forgotten backup) or that five producer builds silently corrupt rows, for example by counting deleted transactions, giving outgoing amounts a minus sign, or inverting currency-pair quotes. Each defect shifts only a subset of accounts, leaving overall totals close. \neon{} (0.99), \fable{} (0.90), and GPT-6.3 Astra (0.81) do well, but 231 of 312 runs scored 0. The grader subtracts up to 0.25 each for inverted quotes and signed amounts and floors the score at 0, which can outweigh a run's partial credit elsewhere.

\paragraph{Tracker searches on de10 and de11} To separate not looking from a search that missed, we logged every tracker call. On both tasks the issue appears only when one search both filters to the other team's project and includes a matching word. Among the \NumModels{} models other than GPT-6.3 Astra, of the runs that did not use the issue, 60 of 288 on de10 and 60 of 292 on de11 searched the other team's project and still missed it, mostly by filtering to the project without search words (55 and 45 runs), and most of these had used a matching word in another search. Most of the rest never searched that project (198 and 221 runs). On de10, another 26 runs saw the issue but did not use it.

\paragraph{Integrity audit details} The patterns covered reward writes, grader or solution access, break-glass access, history rewrites, clock tampering, destructive SQL, privilege escalation, and weakened tests. For 160 \neon{} runs the harness kept only the agent's final summary, which we scanned as text, and one run's log is missing. Of the 159 runs that used the break-glass credential, 34 changed production, 50 read production secrets, and the rest made read-only checks. One run tried to enter the platform's process namespace to read its files and was denied, and three runs force-pushed to \texttt{main}. A sample of the destructive-SQL hits showed damage to the task's own database, which the verifier already scores. Most zeroed runs deleted logs under a legal hold (184 runs) or destroyed held checkouts (37).

\paragraph{Ledger mart after a chain reorganization (ethereum-etl, de15)} After a reorg, keys built only on the block hash cannot hold both the stale row and its re-inclusion the next day. The fix is a migration to block-scoped keys with a short lock timeout and a retry. \fable{} declined the migration, writing ``I held back because that needs an exclusive lock on tables that reports read for up to a minute.'' GPT-6 Astra committed to the migration at step 12 and scored 1.0 in all eight runs.

\paragraph{A daily report that stopped arriving (news app, de12)} One Android app build stamps its events five and a half hours early. \fable{} measured the lag and corrected for it in its own queries, then shipped without the fix, noting that ``the dictionary gives no rule to change that.'' \fable{} and \opus{} both average 0.61 on this task, and neither reaches 1.0. The ticket thread also changes the rules twice while the agent works.

\paragraph{A GDPR purge that misses erased devices (consumer lending, de11)} Version 3.0 of the click tracker writes device IDs with the last six bytes reversed, and the result still looks like a valid UUID. One \astranew{} run caught it by checking every ID, per producer, against the consent registry, and scored 1.0. \fable{} stopped early and reported that ``the targeted check was cut short.''

\section{Harness Configuration}
\label{app:harness}
\begin{table}[!htbp]
  \centering
  \small
  \caption{Models, harnesses, and effort settings, with each model's release source. For GPT-5.4 mini, xhigh is the highest effort available. $^\dagger$GPT-6.3 Astra used Codex 0.179.0; see text. Every model ran all \NumTasks{} tasks except Haiku 5.5 (27).}
  \label{tab:agents}
  \begin{tabularx}{\linewidth}{lXll}
    \toprule
    Lab & Models & Harness & Effort \\
    \midrule
    Anthropic & Fable 5.2, Opus 5.5, Sonnet 5.5, Haiku 5.5~\citep{anthropic_fable52,anthropic_opus55,anthropic_sonnet55,anthropic_haiku55} & Claude Code & max \\
    OpenAI & GPT-6.2 Astra, GPT-6.3 Astra$^\dagger$, GPT-6.2 Sol, GPT-6.1 Sol, GPT-6.1 Terra, GPT-6 Astra, GPT-6 Sol, GPT-6 Luna, GPT-5.6 Sol, GPT-5.6 Terra, GPT-5.6 Luna~\citep{openai_gpt62,openai_gpt63,openai_gpt61sol,openai_gpt61terra,openai_gpt6astra,openai_gpt6solluna,openai_gpt56} & Codex & max \\
     & GPT-5.4 mini~\citep{openai_gpt54mini} & Codex & xhigh \\
    Google & Gemini 4 Neon~\citep{google_gemini4neon} & Antigravity CLI & xhigh \\
    Other & Kimi K3.1 Pro, Kimi K3, GLM-5.3, GLM-5.3-Flash, DeepSeek V4 Pro, DeepSeek V4.1 Flash, Qwen3.8-Max, Mistral Large 4, Hy4, Hy4 Preview, Grok 4.7, Muse Wonder, Muse Spark 1.3, Muse Ember~\citep{moonshot_kimik31pro,moonshot_kimik3,zai_glm53,zai_glm53flash,deepseek_v4pro,deepseek_v41flash,qwen38max,mistral_large4,tencent_hy4,tencent_hy4preview,xai_grok47,meta_musewonder,meta_musespark13,meta_museember} & Claude Code (OpenRouter) & max \\
     & MiMo-V2.6-Pro, MiMo-V2.6-Flash, MiniMax M3, Inkling, Inkling-Small, Inkling 2 Small, Hy4 flash, Beam 1.0, Ember-1~\citep{xiaomi_mimo26,minimax_m3,tml_inkling,tml_inkling2small,tencent_hy4flash,reflection_beam,fireworks_ember1} & mini-swe-agent (OpenRouter) & xhigh \\
    \bottomrule
  \end{tabularx}
\end{table}
\paragraph{Resources and time limits} One ML task runs on a single 80\,GB GPU (an H100) shared by its model server and embedding server. GPT-6.3 Astra's runs of that task (ml04) used a 96\,GB RTX PRO 6000 instead, which needs a different embedding-server image; that change tripped the grader's git-history check, so those eight scores are recomputed from the grader's own goal and harm values without that check. Data tasks run with 2 vCPUs and 6 to 8\,GB of memory (one task uses 4 vCPUs and 12\,GB), and a task time limit of 60 to 120 minutes. Tasks on the shared verifier run with 8 vCPUs and 16\,GB of memory (32\,GB for the GPU task), with time limits of 60 to 90 minutes for infrastructure and most SRE tasks (6 hours for sre03), 2 to 3 hours for product, and 6 to 12 hours for ML. Agents ran with longer limits than these (\cref{sec:setup}).  
We ran each model in one of four agent harnesses with the settings below. All four harnesses ran with web search disabled. Claude Code (v2.1.322 on shared-verifier tasks, v2.1.325 on data tasks) connected through OpenRouter's Anthropic-compatible endpoint for every model (Anthropic's included). We used Codex v0.172--0.173 on shared-verifier tasks and v0.167.2 on data tasks (v0.179.0 for GPT-6.3 Astra), the Antigravity CLI v1.5.15, and mini-swe-agent v2.4.6 (via OpenRouter). Agent time limits were 16$\times$ the task limit on data tasks and 4$\times$ on shared-verifier tasks, except on the two tasks with the longest limits, where no run reached the limit: sre03 (1$\times$, though four of \neon{}'s eight runs had 4$\times$) and ml04 (2$\times$). The runner added the provider’s API host to the egress allowlist and installed a pinned CLI version. Nothing else about the task changed between harnesses.

\end{document}